\pdfoutput=1
\documentclass[10pt,twocolumn,letterpaper]{article}

\usepackage[pagenumbers]{cvpr}

\usepackage{amsthm}
\usepackage{mathtools}
\usepackage{multirow}
\usepackage{tikz}
\usetikzlibrary{shapes.geometric, decorations.pathreplacing, calc}
\usepackage{algorithm}
\usepackage{algpseudocode}

\setlist{itemsep=1pt,topsep=2pt,parsep=0pt}
\IfFileExists{dsfont.sty}{\usepackage{dsfont}\newcommand{\ind}{\mathds{1}}}%
  {\newcommand{\ind}{\ensuremath{\mathrm{1\!\!1}}}}

\DeclareMathOperator*{\argmax}{arg\,max}

\newcommand{\BC}{\mathrm{BC}}
\newcommand{\DB}{D_{B}}
\newcommand{\one}{\mathbf{1}}

\newtheorem{proposition}{Proposition}
\theoremstyle{definition}

\definecolor{cvprblue}{rgb}{0.21,0.49,0.74}
\usepackage[breaklinks,colorlinks,allcolors=cvprblue]{hyperref}

\def\confName{CVPR}
\def\confYear{2027}

\title{TCut: Biadjacency Transpose Graphs and Degree-Based Cluster Estimation for Unsupervised Zero-Shot Image Segmentation}

\author{Tanmay Kulkarni$^1$, \quad Pedro Gronda Garrigues$^2$, \quad Marta Tintore Gazulla$^3$,\\ \quad Vasco Xu$^4$,
\quad Karan Ahuja$^3$, \quad Mar Gonzalez-Franco$^3$ \\
$^1$University of Washington \;\; 
$^2$Tsinghua University \;\;
$^3$Google \;\;
$^4$University of Chicago \\
\tt\small{tanmayhk@uw.edu}\;\;
\tt\small{pei-dl26@mails.tsinghua.edu.cn}\\
\tt\small{\{martatintore, karanahuja, margon\}@google.com}\;\;
\tt\small{vascoxu@uchicago.edu} \\
}

\begin{document}
\twocolumn[{%
\renewcommand\twocolumn[1][]{#1}%
\maketitle
\begin{center}
    \centering
    \captionsetup{hypcap=false}
    \includegraphics[width=\textwidth]{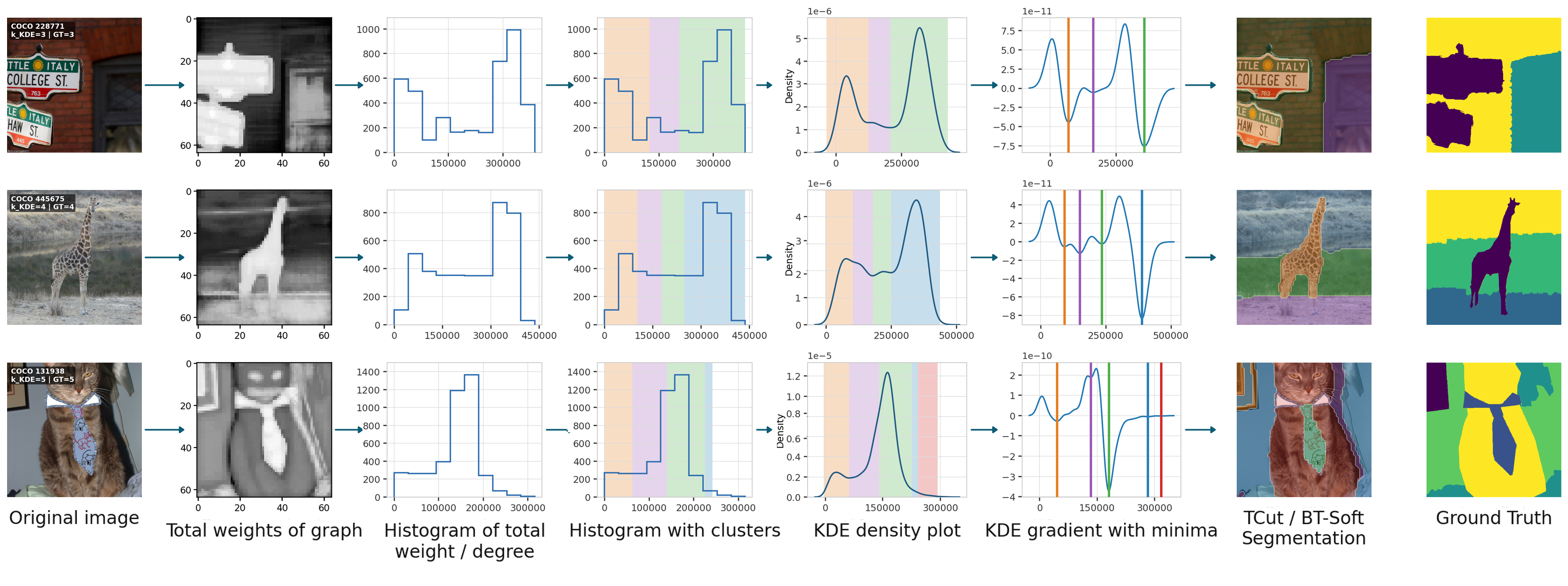}
    \captionof{figure}{We introduce \textbf{TCut}, an unsupervised zero-shot segmentation framework that builds a more efficient biadjacency transpose graph from Stable Diffusion self-attention features and counts clusters faster with a kernel density estimate of its degree distribution.}
    \label{fig:tcut_banner}
\end{center}
}]

\begin{abstract}

Unsupervised zero-shot image segmentation has emerged as a compelling application of pre-trained Stable Diffusion (SD) models, whose self-attention layers encode rich spatial and semantic structure. Building on this line of work, we propose TCut, a graph-based framework with two main contributions. First, we interpret anchor-to-patch similarities, computed with the Bhattacharyya distance measure, as a bipartite graph and project it onto the image patches. The resulting \emph{biadjacency transpose} (BT) graph is supported by a Hellinger-geometry bound that justifies comparing patches through shared anchors. Through a thin SVD, its normalized spectral clustering, including the Laplacian eigenvalues needed for related techniques like the eigengap heuristic and Normalized Cut, can be computed from the small anchor-by-patch matrix, which substantially reduces memory and computation relative to a dense patch graph. Second, we introduce a fully analytical estimate of the number of object groups, obtained by fitting a kernel density estimate to the degree distribution of the BT graph and counting the local minima of its gradient. Compared to the classic eigengap heuristic for pre-segmentation cluster counting, our estimation method on a BT graph recovers the number of salient object clusters for COCO-Stuff-27 images about $1.65\times$ faster with the lowest error and highest accuracy. When applied in a spectral clustering algorithm on the same images, TCut outperforms DiffCut in mask quality but remains behind state-of-the-art methods from DiffSeg and MAN-C. We analyze the causes of this gap, tracing it to a combination of similar-size regions and fragmented backgrounds.
\end{abstract}
\section{Introduction}
\label{sec:intro}

Semantic segmentation divides an image into regions of shared semantics and underpins applications such as image editing, medical imaging, and autonomous driving~\cite{diffseg}. We consider the more demanding setting of \emph{unsupervised zero-shot} segmentation, in which no per-pixel labels, target categories, or task-specific training are available.

Recent work has shown that the self-attention layers of Stable Diffusion (SD)~\cite{rombach2022ldm} already encode strong spatial and semantic structure. DiffSeg~\cite{diffseg} observed that image patches belonging to the same object tend to attend to the same regions of the image (\emph{inter-attention similarity}). It compares the attention maps of a grid of anchor points with all other maps using Kullback--Leibler (KL) divergence and merges similar maps iteratively. Subsequent methods replace merging with spectral graph cuts. DiffCut~\cite{diffcut} applies recursive Normalized Cut (NCut)~\cite{shi2000ncut} to features of a larger diffusion model, while MAN-C~\cite{manc} treats the attention maps as a random walk over patches and terminates the recursion with the Minimum Average Node Cut criterion~\cite{manc_original}.

These approaches have two limitations. First, comparing patches is computationally expensive: DiffSeg requires KL divergence in both directions and several greedy merging passes without a global objective, and spectral methods on a full patch graph require a large-scale eigendecomposition. Second, recursive cut methods determine the number of segments only \emph{during} partitioning. The complexity of a scene therefore cannot be queried before segmentation, and an inaccurate early cut is never revisited.

We therefore ask whether a patch graph can be constructed efficiently from DiffSeg's anchor comparisons, clustered exactly, and used to predict the number of segments before any mask is computed. TCut addresses this question with two components:

\begin{enumerate}
    \item \textbf{The biadjacency transpose (BT) graph.} DiffSeg's anchor-to-patch similarities form a bipartite graph with biadjacency matrix $B$. Projecting this graph onto the patches, $A=B^{\top}B$, gives a symmetric patch graph in which two patches are similar when they attend to the same anchors~\cite{newman2001collab,zhou2007bipartite,latapy2008twomode}. A bound from Hellinger geometry formalizes this similarity through shared anchors (Proposition~\ref{prop:hellinger}). Because $A$ has low rank, normalized spectral clustering of $A$ reduces \emph{exactly} to a small singular value decomposition (SVD) of a matrix built from $B$, so that the full patch graph never needs to be formed (Proposition~\ref{prop:thin_svd}). The same decomposition also yields the Laplacian eigenvalues required by the eigengap heuristic.
    \item \textbf{Cluster forecasting from degrees.} The distribution of vertex degrees of the thresholded BT graph has modes that correspond to regions of different sizes (Proposition~\ref{prop:block_degree}). Counting the modes of a smoothed degree histogram yields a prediction of the number of clusters before any eigenvector or mask is computed. This methodology is not only faster than the classic eigengap heuristic with the incorporation of an FFT KDE, but more accurate in predicting salient, large object clusters in an image.
\end{enumerate}

TCut achieves competitive mask quality but does not surpass the strongest existing methods. We therefore analyze the causes of the remaining gap: regions of equal size that merge into a single degree mode, and fragmented backgrounds whose degrees are widely spread (both defined formally in Section~\ref{sec:deg-cluster-est}). Appendix~\ref{sec:semantic-appendix} additionally describes an extension that assigns names to the masks (\emph{Semantic TCut}).
\section{Related Work}
\label{sec:related}

\paragraph{Segmentation from diffusion attention.}
DiffSeg~\cite{diffseg} demonstrated that the self-attention maps of a frozen SD model can be converted into masks without training. It samples a grid of anchor points, measures the (symmetrized) KL divergence between each anchor's attention map and every other map, and merges maps that are sufficiently similar. DiffCut~\cite{diffcut} replaces merging with recursive NCut on cosine similarities of features from the last decoder block of SDXL. MAN-C~\cite{manc} reads aggregated SD attention as the transition matrix of a random walk, applies recursive NCut, and halts automatically with the Minimum Average Node Cut criterion~\cite{manc_original}. In each of these methods, the number of segments is determined during segmentation. In contrast, TCut predicts it beforehand and then performs a single spectral clustering.

\paragraph{Graph methods on ViT features.}
Prior to diffusion models, graphs over self-supervised ViT patch features were widely used. LOST~\cite{lost} selects the patch of lowest degree in a thresholded graph as a seed for a foreground object, on the premise that compact objects correlate with fewer patches than the background. TokenCut~\cite{tokencut} bipartitions a ViT affinity graph with one Normalized Cut, and MaskCut~\cite{maskcut} repeats this to find several objects. LOST's use of vertex degree is conceptually related to ours; however, we exploit the \emph{entire} degree distribution to estimate the number of regions in a scene.

\paragraph{Bipartite projections and fast spectral methods.}
Projecting a bipartite graph onto one of its vertex sets is a standard technique in network science~\cite{newman2001collab,zhou2007bipartite,latapy2008twomode}. In spectral clustering, Normalized Cut on a bipartite graph reduces to an SVD of its normalized biadjacency matrix~\cite{dhillon2001,zha2001bipartite}, which motivates anchor and landmark methods such as AnchorGraph~\cite{anchorgraph}, LSC~\cite{lsc}, and bipartite multi-view clustering~\cite{li2015mvsc}. In vision, other fast spectral approaches use a linear PCA subspace of patches~\cite{leordeanu2014} or 3D power iteration in SFSeg++~\cite{sfsegpp}. Anchor-graph methods and recommender projections normalize away the anchor mass, which forces every vertex degree to $1$ and eliminates all degree information. In contrast, we retain the \emph{unnormalized} projection, since its degrees encode the region-size signal used to count clusters, and apply normalization only within the spectral step.
\section{Methods}
\label{sec:methods}

\subsection{Bipartite Projection and Transitive Inter-Attention Similarity}
\label{sec:bt-attention-graph-construction}

\paragraph{Setup and notation.}
Following DiffSeg~\cite{diffseg}, we extract self-attention tensors from the decoder of a frozen Stable Diffusion v1.4 U-Net and aggregate them to a $64\times 64$ grid of \emph{patches}, $\mathcal{V}_P$, with $n=|\mathcal{V}_P|=4096$. Each patch $i$ has an attention map $P_i$, a probability distribution over all patches. A uniform $16\times16$ subset $\mathcal{V}_S\subset\mathcal{V}_P$ of $m=|\mathcal{V}_S|=256$ patches serves as \emph{anchors}, so the sampling ratio is $r=m/n=1/16$.

\paragraph{Bhattacharyya affinity.}
DiffSeg compares each anchor $k$ with each patch $i$ using KL divergence evaluated in both directions. We instead adopt the symmetric \emph{Bhattacharyya coefficient}~\cite{bhattacharyya1943},
\begin{equation}
    \BC(P_k, P_i) = \sum_{x} \sqrt{P_k(x)\,P_i(x)} \in [0, 1],
    \label{eq:bc}
\end{equation}
and the \emph{Bhattacharyya distance} $\DB(P_k,P_i)=-\ln \BC(P_k,P_i)\in[0,\infty]$. A distance of $0$ indicates identical distributions ($\BC=1$), so \emph{small distances indicate closeness}. As the overlap between the distributions decreases, $\BC\to0$ and the distance grows to $\infty$, so \emph{large distances indicate dissimilarity}. All coefficients can be computed with a single matrix product, and each pair requires one evaluation rather than two. We collect the distances in the \emph{divergence matrix} $D\in\mathbb{R}_{\ge0}^{m\times n}$ with $D_{ki}=\DB(P_k,P_i)$, and the affinities in the \emph{biadjacency matrix}
\begin{equation}
    B_{ki} = e^{-D_{ki}} = \BC(P_k, P_i) \in [0,1].
\end{equation}
A large $B_{ki}$ therefore indicates that anchor $k$ and patch $i$ attend to similar regions. $B$ is the biadjacency matrix of the bipartite graph $G=(\mathcal{V}_S,\mathcal{V}_P,E)$ between anchors and patches.

\begin{figure}[t]
    \centering
    \includegraphics[trim=15 20 15 20,clip,width=0.29\textwidth]{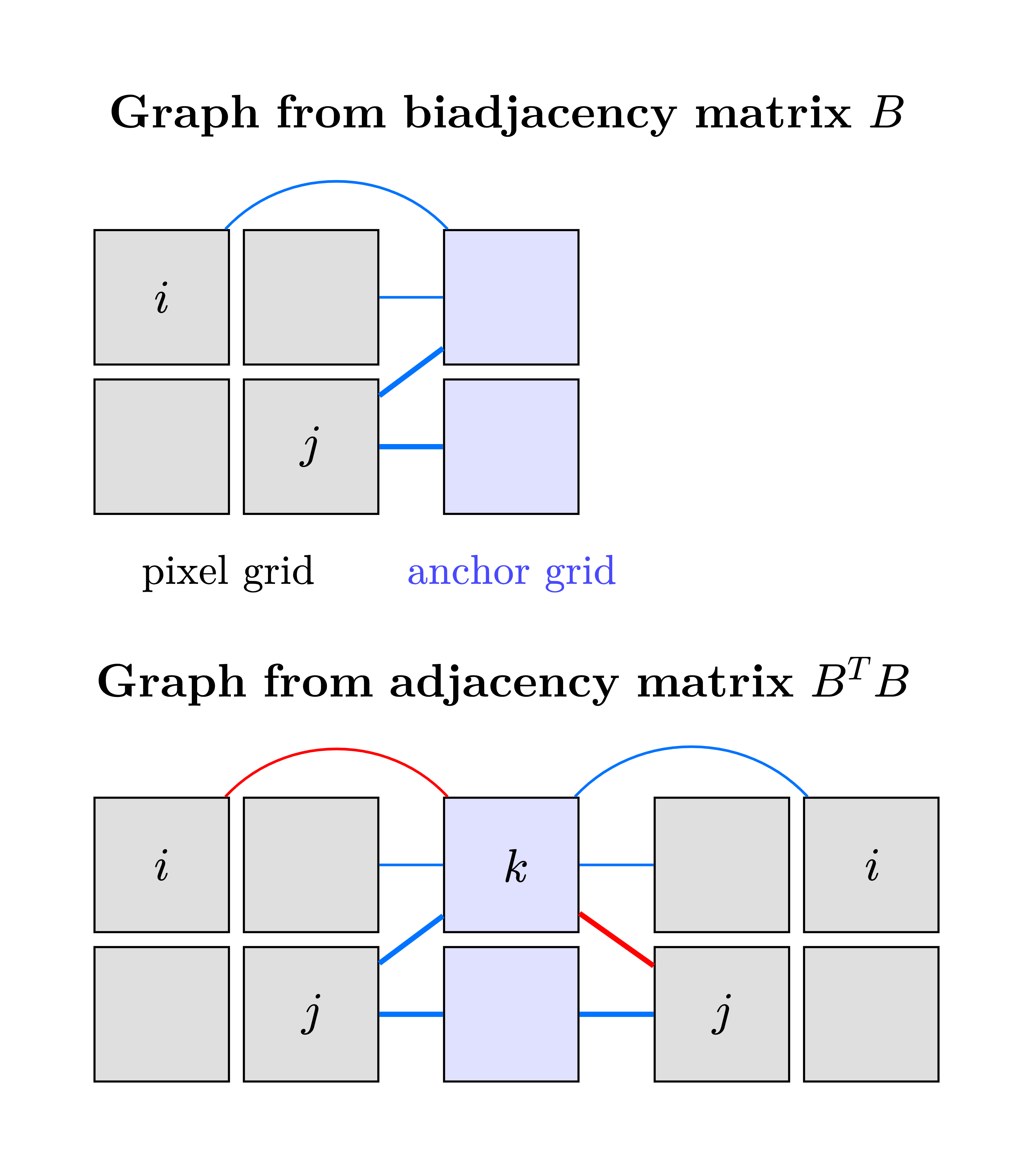}
    \caption{The biadjacency transpose (BT) graph. Top: bipartite graph between patches and anchors, with biadjacency matrix $B$. Bottom: the BT graph $A=B^{\top}B$ connects patches $i$ and $j$ through every shared anchor $k$ (red path is one such two-hop path), so patches are compared \emph{via} the anchors instead of directly.}
    \label{fig:bt-graph-diagram}
\end{figure}

\paragraph{The BT graph.}
By inter-attention similarity, patches on the same object attend to similar regions, so $\BC(P_i,P_j)$ should be large for such pairs. Evaluating it for all pairs of patches, however, requires $O(n^2)$ comparisons. We therefore compare patches \emph{through the anchors} by projecting $G$ onto the patches:
\begin{equation}
    A = B^{\top} B \in \mathbb{R}_{\ge 0}^{n \times n}, \qquad A_{ij} = \sum_{k \in \mathcal{V}_S} B_{ki}\,B_{kj}.
    \label{eq:bt_gram}
\end{equation}
We call $A$ the \emph{biadjacency transpose} (BT) graph (Figure~\ref{fig:bt-graph-diagram}). Formally, the BT graph is a \emph{one-mode bipartite projection} of the graph represented by the biadjacency matrix $B$.

Notably, term $B_{ki}B_{kj}$ is the strength of the two-hop path $i\to k\to j$, and it approaches $1$ only when \emph{both} patches attend strongly to anchor $k$. The sum aggregates this evidence over all anchors.

\paragraph{Justification of the anchor-mediated comparison.}
Similarity through a single anchor is not automatically transitive; we therefore make two ideas precise. The first is a guarantee that holds when an anchor matches both patches closely. The Bhattacharyya coefficient is related to the Hellinger distance $D_H(P,Q)=\tfrac{1}{\sqrt2}\|\sqrt P-\sqrt Q\|_2$ by $\BC=1-D_H^2$. Since $D_H$ is a metric, it satisfies the triangle inequality, which yields the following bound.

\begin{proposition}[Hellinger co-attention bound]
\label{prop:hellinger}
Let $k$ be an anchor and $i,j$ patches, and put $s=\sqrt{1-B_{ki}}+\sqrt{1-B_{kj}}$. If $s\le 1$, then
\begin{equation}
    \BC(P_i,P_j) \;\ge\; 1 - s^2 .
    \label{eq:hellinger_bound}
\end{equation}
Equivalently, in terms of the divergence matrix, if $s=\sqrt{1-e^{-D_{ki}}}+\sqrt{1-e^{-D_{kj}}}<1$, then
\begin{equation}
    \DB(P_i,P_j) \;\le\; -\ln\!\big(1 - s^2\big).
    \label{eq:hellinger_bound_D}
\end{equation}
\end{proposition}
\noindent The proof is given in Appendix~\ref{sec:proof_hellinger}. For small distances, $s^2\approx(\sqrt{D_{ki}}+\sqrt{D_{kj}})^2$, so that $\sqrt{\DB}$ behaves approximately like a metric: two patches that are both close to the same anchor are themselves close to each other.

The second idea concerns anchors that lie on an object boundary. Suppose that an anchor $k$ distributes its attention evenly between two objects with disjoint supports. A patch on either object then has affinity $B_{ki}=\BC=1/\sqrt2\approx0.71$ with the anchor. In this case $s\approx1.08>1$, so Proposition~\ref{prop:hellinger} provides no guarantee, which is the appropriate outcome since the two patches belong to different objects. A single boundary anchor can thus link two objects. However, $A_{ij}$ sums over \emph{all} anchors, which limits this effect: two patches on the same object share many interior anchors, each contributing a product close to $1$, whereas two patches on different objects share only the few boundary anchors, each contributing about $0.5$. The many consistent anchors therefore dominate the few spurious ones. This consensus weakens for small objects that contain few anchors, which is consistent with the under-segmentation of small classes discussed in Section~\ref{sec:sota_comp}.

\subsection{Exact Low-Rank Spectral Partitioning}
\label{sec:spectral-clustering}

Given $A$ and a number of clusters $k$, normalized spectral clustering~\cite{shi2000ncut,vonluxburg2007} takes the $k$ eigenvectors with the smallest eigenvalues of the symmetric normalized Laplacian
\begin{equation}
    L_{\mathrm{sym}} = I_n - D_P^{-1/2} A D_P^{-1/2},
    \label{eq:lsym}
\end{equation}
where $D_P=\mathrm{diag}(d_1,\dots,d_n)$ is the \emph{degree matrix} with degrees $d_i=\sum_j A_{ij}$. It then normalizes the rows of the resulting $n\times k$ embedding and clusters the patches with $k$-means. Forming the dense $4096\times4096$ matrix $A$ and decomposing it requires $O(n^2)$ memory and $O(n^3)$ time. However, $A=B^{\top}B$ has rank at most $m\ll n$, which can be exploited directly.

\begin{proposition}[Exact thin SVD spectral equivalence]
\label{prop:thin_svd}
Let $B\in\mathbb{R}_{\ge0}^{m\times n}$ with $m\le n$ and no all-zero columns, and let $A=B^{\top}B$.
\begin{enumerate}
    \item The degree vector satisfies $\mathbf d=A\one_n=B^{\top}(B\one_n)$. It needs $O(mn)$ operations (about $2mn$) and $O(m+n)$ extra memory, without forming $A$.
    \item Let $\tilde B=BD_P^{-1/2}\in\mathbb{R}^{m\times n}$ with thin SVD $\tilde B=U\Sigma V^{\top}$, singular values $\sigma_1\ge\dots\ge\sigma_m\ge0$, and $V=[\mathbf v_1,\dots,\mathbf v_m]\in\mathbb{R}^{n\times m}$. Then each $\mathbf v_r$ is a unit eigenvector of $L_{\mathrm{sym}}$ with eigenvalue $\lambda_r=1-\sigma_r^2\in[0,1]$, and the remaining $n-m$ eigenvalues of $L_{\mathrm{sym}}$ all equal $1$.
\end{enumerate}
\end{proposition}

The proof is given in Appendix~\ref{sec:proof_thin_svd}. Proposition~\ref{prop:thin_svd} thus recovers exactly the eigenvectors and eigenvalues of the normalized Laplacian. These are the quantities used by normalized spectral clustering, and the eigenvalues are additionally required by the eigengap heuristic (Section~\ref{sec:deg-cluster-est}). For any $k\le m$, the $k$ smallest eigenvectors of $L_{\mathrm{sym}}$ are the top-$k$ right singular vectors $V_k$ of $\tilde B$. We compute them from the small $m\times m$ matrix $\tilde B\tilde B^{\top}=U\Sigma^2U^{\top}$ and set $V_k=\tilde B^{\top}U_k\Sigma_k^{-1}$. This requires $O(m^2n+m^3)$ time and $O(mn)$ memory, compared with $O(n^3)$ time and $O(n^2)$ memory for the dense eigendecomposition of $A$. For $n=4096$ and $m=256$, this corresponds to approximately $16\times$ less memory and, counting leading-order terms only, approximately $240\times$ fewer operations. Eigenvectors are defined only up to sign (and up to rotation within a repeated eigenvalue), so the embedding coincides with the dense one up to such an orthogonal change of basis. Row normalization and $k$-means are invariant to this change, so the resulting clustering is equivalent in exact arithmetic; we do not claim bit-identical masks.

\begin{figure*}[t]
    \centering
    \includegraphics[width=0.92\textwidth]{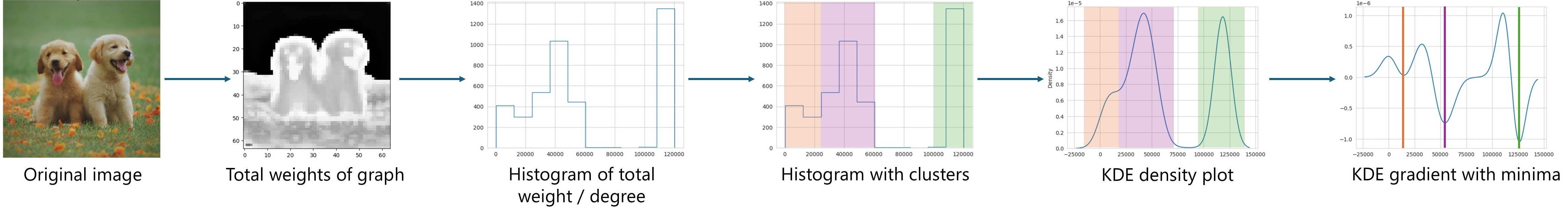}
    \caption{Estimating the number of clusters ($\hat{k}=3$) on a natural image. From left to right: input image; spatial map of the binarized BT degrees $\hat{d}_i$; histogram of the degrees; histogram with the three groups colored; Gaussian KDE $\hat{f}$; and its derivative $\hat{f}'$ with three strict local minima (vertical lines). The orange group is only a \emph{shoulder} of the purple peak in $\hat{f}$, so counting peaks of $\hat{f}$ would miss it, but it still produces a minimum of $\hat{f}'$. The two puppies form an equal-sized pair and share one mode. Colored regions were annotated by hand for illustration only.}
    \label{fig:degree_example}
\end{figure*}

\subsection{Predicting the Number of Clusters from Degrees}
\label{sec:deg-cluster-est}

Spectral clustering requires the number of clusters $k$ in advance. We estimate it from the degrees of the BT graph, prior to any SVD.

\paragraph{Binarized degrees.}
To suppress weak background attention, we retain only strong anchor--patch links using a threshold $\tau_B$ (calculated in Section~\ref{sec:comparisons}):
\begin{equation}
    \hat{B}_{ki} = \ind\!\left[D_{ki} < \tau_B\right] = \ind\!\left[B_{ki} > e^{-\tau_B}\right] \in \{0, 1\},
    \label{eq:bhat_thresh}
\end{equation}
where $\ind[\cdot]$ is the indicator function ($1$ if its condition holds, $0$ otherwise) and $\tau_B=0.50$, i.e.\ $\BC>e^{-0.5}\approx0.607$. This value corresponds to DiffSeg's first-pass KL threshold of $0.90$. Proposition~\ref{prop:hellinger} clarifies how selective this threshold is. Consider two patches that are both linked to the same anchor, with affinities $B_{ki}=a$ and $B_{kj}=b$. By the proposition, this single anchor alone guarantees that the two patches satisfy the same criterion, $\BC(P_i,P_j)\ge e^{-\tau_B}$, whenever $\sqrt{1-a}+\sqrt{1-b}\le\sqrt{1-e^{-\tau_B}}$. For $\tau_B=0.5$, the pairs $(a,b)\in[0,1]^2$ satisfying this condition form a region of area
\begin{equation}
    \int_{e^{-\tau_B}}^{1}\Big(\sqrt{1-e^{-\tau_B}}-\sqrt{1-x}\Big)^{2}dx \approx 2.58\%
\end{equation}
of the unit square. Hence only tightly co-attending pairs of anchor--patch links certify a direct link on their own, whereas all remaining links rely on agreement among many anchors (Section~\ref{sec:bt-attention-graph-construction}). Using Proposition~\ref{prop:thin_svd}(1), all binarized degrees $\hat d_i=(\hat B^{\top}\hat B\one_n)_i$ can be obtained in $O(mn)$ additions, without forming $\hat A=\hat B^{\top}\hat B$:
\begin{equation}
    s_k = \sum_{j=1}^{n} \hat{B}_{kj}, \qquad \hat{d}_i = \sum_{k=1}^{m} \hat{B}_{ki}\,s_k .
    \label{eq:fast_degree}
\end{equation}

\paragraph{Degree modes.}
Figure~\ref{fig:degree_example} shows that the degrees separate into groups, each corresponding to a type of region. The following model accounts for this behavior.

\begin{proposition}[Planted-block degree scaling]
\label{prop:block_degree}
Suppose the patches split into $K$ disjoint regions $C_1,\dots,C_K$ of sizes $n_c$, with $m_c=rn_c$ anchors in $C_c$. Let $\Pr[\hat B_{ki}=1]=p_c$ when $k,i\in C_c$ and $=q\ll p_c$ for $k,i$ in different regions, independently. Then, for $i\in C_c$ and up to lower-order terms,
\begin{equation}
    \mathbb{E}[\hat d_i] \approx r\,p_c^2\,n_c^2 \quad (q\to0).
    \label{eq:block_degree}
\end{equation}
The full proof, with the $q$-dependent and self-edge terms, is given in Appendix~\ref{sec:proof_block_degree}.
\end{proposition}

We call $\mu_c=p_cn_c$ the \emph{effective mass} of region $c$, so that $\mathbb{E}[\hat d_i]\approx r\mu_c^2$. This has three consequences.
\begin{enumerate}
    \item \textbf{Retaining an unnormalized projection.} Dividing by the anchor mass $s_k$, as anchor-graph methods do~\cite{anchorgraph}, collapses every degree to $\sum_k\hat B_{ki}$ and removes the scale separation, whereas retaining $s_k$ amplifies coherent regions quadratically. For example, in Figure~\ref{fig:degree_example} a grass region of about $1350$ patches with $p_c\approx0.95$ gives $1350^2\cdot0.95^2/16\approx1.03\times10^5$, which matches the observed peak at $1.1$--$1.2\times10^5$.
    \item \textbf{Equal-scale regions collide.} Regions of similar effective mass have the similar expected degrees, and if their difference is small enough, the two regions share one mode and are counted once, which biases $\hat k$ downward. The two puppies in Figure~\ref{fig:degree_example} illustrate this case.
    
    \item \textbf{Diffuse regions spread out.} A class composed of many fragments covers a wide range of degrees. Such a class does not produce a single compact mode; instead, it yields a wide, skewed spread that can introduce spurious minima or dominate the variance in $k$-means.
\end{enumerate}

\paragraph{Counting modes with a KDE.}
Counting peaks directly on a histogram is sensitive to the bin width, so the degrees are smoothed first. The procedure consists of three steps:
\begin{enumerate}
    \item \textbf{Finding degrees.} Binarize $B$ with Eq.~\eqref{eq:bhat_thresh} and compute all degrees $\hat d_i$ with Eq.~\eqref{eq:fast_degree}.
    \item \textbf{Smoothing.} Fit a Gaussian kernel density estimate (KDE) to $\{\hat d_i\}$,
    \begin{equation}
        \hat{f}(x) = \frac{1}{n h \sqrt{2\pi}} \sum_{i=1}^{n} \exp\!\Big(-\frac{(x - \hat{d}_i)^2}{2h^2}\Big),
        \label{eq:kde}
    \end{equation}
    with Scott's rule of thumb for the bandwidth necessary for smoothing, $h \approx 1.06 \sigma n^{-1/5} \approx 0.2008\sigma$ at $n = 4096$~\cite{scott1992multivariate}, where $\sigma$ is the standard deviation of the degrees.
    \item \textbf{Counting.} Compute the exact gradient $\hat f'$ and set $\hat k$ to the number of \emph{strict local minima of $\hat f'$} (points with $\hat f''=0$ and $\hat f'''>0$).
\end{enumerate}
Each local minimum of $\hat f'$ marks a point at which the density decreases most steeply, so $K$ well-separated modes yield exactly $K$ minima. Counting minima of $\hat f'$ rather than valleys of $\hat f$ also detects \emph{shoulders}: when a small group merges into the rising flank of a larger mode, $\hat f$ remains increasing and exhibits neither a peak nor a valley, yet $\hat f'$ still has a strict local minimum. Figure~\ref{fig:degree_example} demonstrates this on a real image, where counting peaks of $\hat f$ gives $2$ whereas counting minima of $\hat f'$ recovers $\hat k=3$. Further examples of each stage are shown in Appendix~\ref{sec:additional_visualization} (Figure~\ref{fig:kde_estimate_examples}).

Evaluating $\hat f$ and $\hat f'$ directly on a grid of $G$ points costs $O(nG)$. A faster alternative is the FFT-based KDE~\cite{silverman1982fft}. The degrees are first accumulated into a regular grid of $G$ bins (linear binning), and the binned counts are then convolved with a sampled Gaussian kernel, or with its derivative for $\hat f'$, using the fast Fourier transform. This reduces the cost to $O(n+G\log G)$, and the local minima of $\hat f'$ are read directly from the grid. Because the grid approximates the exact estimate, $G$ trades a small amount of accuracy for speed. Section~\ref{sec:degree_eval} reports the resulting time trade-off.

\paragraph{Relation to the eigengap heuristic.}
Proposition~\ref{prop:thin_svd}(2) also allows the classical eigengap rule~\cite{vonluxburg2007,zelnik2004} to be evaluated efficiently on the BT graph. With the sorted eigenvalues $\lambda_r=1-\sigma_r^2(\tilde B)$ of $L_{\mathrm{sym}}$,
\begin{equation}
    \hat{k}_{\mathrm{gap}} = \argmax_{r \in \{2, \dots, k_{\max}\}} \big(\lambda_{r+1} - \lambda_r\big).
    \label{eq:eigengap}
\end{equation}
The degree-based estimate requires only $O(mn)$ operations and no SVD, whereas the eigengap requires the SVD of $\tilde B$ ($O(m^2n+m^3)$). On the continuous graph $A=B^{\top}B$, the gap between the first two eigenvalues typically dominates and biases $\hat k_{\mathrm{gap}}$ toward $2$~\cite{vonluxburg2007}. Binarizing $B$ restores a nearly block-diagonal structure and improves the eigengap, but it remains less accurate than the degree-based estimate (Section~\ref{sec:degree_eval}).
\section{Experiments}
\label{sec:experiments}

\subsection{Setup and Overview}
\label{sec:setup}

Following prior work~\cite{diffseg,diffcut,manc}, we evaluate on the validation split of \textbf{COCO-Stuff-27}~\cite{caesar2018coco} (27 coarse object and stuff classes), using attention maps from a frozen Stable Diffusion v1.4 U-Net~\cite{rombach2022ldm} with no fine-tuning, prompts, or labels. Predicted masks are matched to classes by Hungarian assignment~\cite{diffseg,manc}, and we report pixel accuracy (\textbf{ACC}), mean IoU (\textbf{mIoU}), and Dice score (\textbf{F1}). The experiments are organized as follows. Section~\ref{sec:sota_comp} compares TCut with prior work on full images. Section~\ref{sec:degree_eval} studies the estimate of the number of clusters, which strongly influences the quality of one-shot spectral clustering. Section~\ref{sec:comparisons} examines the effect of these optimizations: looking at the causes of this performance gap, improvements in computational cost, and the effect of the Bhattacharyya substitution and calibrating thresholds. Finally, Section~\ref{sec:semantic-section} briefly mentions the preliminary semantic extension to TCut, which is described in Appendix~\ref{sec:semantic-appendix}.

\subsection{Main Comparison on COCO-Stuff-27}
\label{sec:sota_comp}

\begin{table}[t]
\centering
\caption{Unsupervised zero-shot segmentation on COCO-Stuff-27 under the standard full-image protocol (background included for all methods). MAN-C numbers are the best-mIoU settings of Table~3 in~\cite{manc}. Best in \textbf{bold}.}
\label{tab:state_of_the_art}
\resizebox{\columnwidth}{!}{%
\begin{tabular}{llccc}
\toprule
\textbf{Method} & \textbf{Partitioning / $k$ rule} & \textbf{ACC $\uparrow$} & \textbf{mIoU $\uparrow$} & \textbf{F1 $\uparrow$} \\
\midrule
MAN-C (Scaled MinCut)~\cite{manc} & Recursive MinCut & 45.9 & 23.8 & 36.1 \\
DiffCut~\cite{diffcut} & Recursive NCut & 59.6 & 31.3 & 44.5 \\
DiffSeg~\cite{diffseg} & Iterative KL merge & 72.5 & 43.6 & 58.5 \\
MAN-C (NCut)~\cite{manc} & Recursive NCut & \textbf{74.1} & \textbf{46.6} & \textbf{60.8} \\
\midrule
TCut (KL) & Predicted $\hat k$ + spectral & 62.7 & 35.3 & 49.8 \\
TCut (Bhat.) & Predicted $\hat k$ + spectral & 63.6 & 35.8 & 50.2 \\
\bottomrule
\end{tabular}%
}
\end{table}

Table~\ref{tab:state_of_the_art} compares TCut, with both KL and Bhattacharyya affinities, against DiffSeg, DiffCut, and MAN-C. Following~\cite{manc}, we compare against all three algorithms using SD v1.4 (either using its self-attention features, or for just its encoder features), evaluating all methods with the background included. TCut (Bhat.) reaches $63.6\%$ ACC, $35.8\%$ mIoU, and $50.2\%$ F1. It outperforms DiffCut on all three metrics ($+4.0$ ACC, $+4.5$ mIoU, $+5.7$ F1) and MAN-C with Scaled MinCut ($+12.0$ mIoU). It trails DiffSeg by $7.8$ mIoU and MAN-C (NCut) by $10.8$ mIoU. The KL and Bhattacharyya variants are within $0.5$ mIoU of each other, so the cheaper symmetric affinity retains the grouping information of KL divergence. 

Two factors account for this gap. 
Firstly, as predicted by Proposition~\ref{prop:block_degree}, equal-scale regions share one degree mode which biases $\hat k$ downward, and diffuse backgrounds absorb several eigenvectors. Secondly, DiffSeg and MAN-C refine their partitions adaptively, either by repeated local merging or by recursive two-way cuts that can isolate sub-regions of a heterogeneous background. TCut runs a single global $k$-means on the top-$\hat k$ eigenvectors.  Both effects cause one-shot clustering to under-segment smaller classes.

\subsection{Predicting the Number of Clusters}
\label{sec:degree_eval}

To separate the final segmentation mask quality from the accuracy of the given number of clusters; we therefore evaluate the estimate of $k$ separately, in three parts.

\paragraph{1. An oracle reference.}
We first determine which $k$ performs best when labels may be used. We set $k$ to the number of ground-truth COCO segments larger than a fraction $\phi$ of the image area and vary $\phi$ (Table~\ref{tab:diagnostics}, top). The value $\phi=3.81\%$ (about $10{,}000$ pixels at $512\times512$) performs best by a clear margin. We call the ground-truth segments above this threshold the \emph{salient clusters} and write $k^*$ for their number. It attains the highest pixel accuracy of the sweep, $77.1\%$, which is above every full-image result in Table~\ref{tab:state_of_the_art} (the best there is MAN-C NCut, $74.1\%$), and the best scores with the largest mask omitted ($79.2\%$ ACC and $45.6\%$ mIoU). Matching the number of \emph{large} regions is therefore the most important factor. Since this oracle requires labels and the sweep uses only $15$ images, we treat it as a reference rather than as a method.

\begin{table}[h]
\centering
\renewcommand{\arraystretch}{0.92}
\caption{\textbf{Diagnostic study} (not for direct comparison with Table~\ref{tab:state_of_the_art}). Top: oracle $k$ from the number of ground-truth segments larger than $\phi$ (15 images). Bottom: omitting the largest predicted mask as a proxy for the background (\emph{largest omitted}). The best $\phi$ is in \textbf{bold}.}
\label{tab:diagnostics}
\resizebox{\columnwidth}{!}{%
\begin{tabular}{llcccc}
\toprule
\textbf{Split} & \textbf{Configuration} & \textbf{Eval.} & \textbf{ACC $\uparrow$} & \textbf{mIoU $\uparrow$} & \textbf{F1 $\uparrow$} \\
\midrule
15 imgs & $\phi = 0.38\%$ ($1\text{k}$ px)   & Full & 64.5 & 34.0 & 45.3 \\
15 imgs & $\phi = 0.76\%$ ($2\text{k}$ px)   & Full & 65.3 & 31.3 & 44.8 \\
\textbf{15 imgs} & $\boldsymbol{\phi = 3.81\%}$ \textbf{($10\text{k}$ px)}  & \textbf{Full} & \textbf{77.1} & 27.7 & \textbf{48.9} \\
15 imgs & $\phi = 11.44\%$ ($30\text{k}$ px) & Full & 74.0 & 27.9 & 33.0 \\
15 imgs & Fixed binary ($k = 2$)             & Full & 68.0 & 22.3 & ---  \\
\midrule
15 imgs & $\phi = 0.38\%$                    & Largest omitted & 72.1 & 39.1 & 48.9 \\
\textbf{15 imgs} & $\boldsymbol{\phi = 3.81\%}$ & \textbf{Largest omitted} & \textbf{79.2} & \textbf{45.6} & \textbf{55.7} \\
80 imgs & TCut (Bhat.)        & Full / omitted  & 62.1 / 68.2 & 31.5 / 40.6 & 44.2 / 54.4 \\
200 imgs& TCut (KL)           & Full / omitted  & 61.7 / 69.9 & 35.9 / 48.2 & 50.5 / 63.2 \\
Full & TCut (Bhat.) & Full / omitted & 63.6 / 69.4 & 35.8 / 46.2 & 50.2 / 62.0 \\
Full & TCut (KL)    & Full / omitted & 62.7 / 70.5 & 35.3 / 47.1 & 49.8 / 62.9 \\
\bottomrule
\end{tabular}%
}
\end{table}

\paragraph{2. Recovering the salient clusters accurately.}
We next test whether an estimate $\hat k$ recovers $k^*$ without labels. On $5{,}000$ COCO-Stuff validation images, we compare the degree-based estimator (Scott bandwidth, $\tau_B=0.50$, no labels, no tuning; \emph{TCut KDE}) with the eigengap heuristic on the weighted graph $A$ and the binarized graph $\hat A$, with the smallest allowed count set to $1$ or $2$, a relative-gap variant, and with counting peaks of $\hat f$ in place of minima of $\hat f'$. These results are collected in Table~\ref{tab:eigengap_vs_kde}. 

\begin{figure*}[t]
    \centering
    \includegraphics[width=0.92\textwidth]{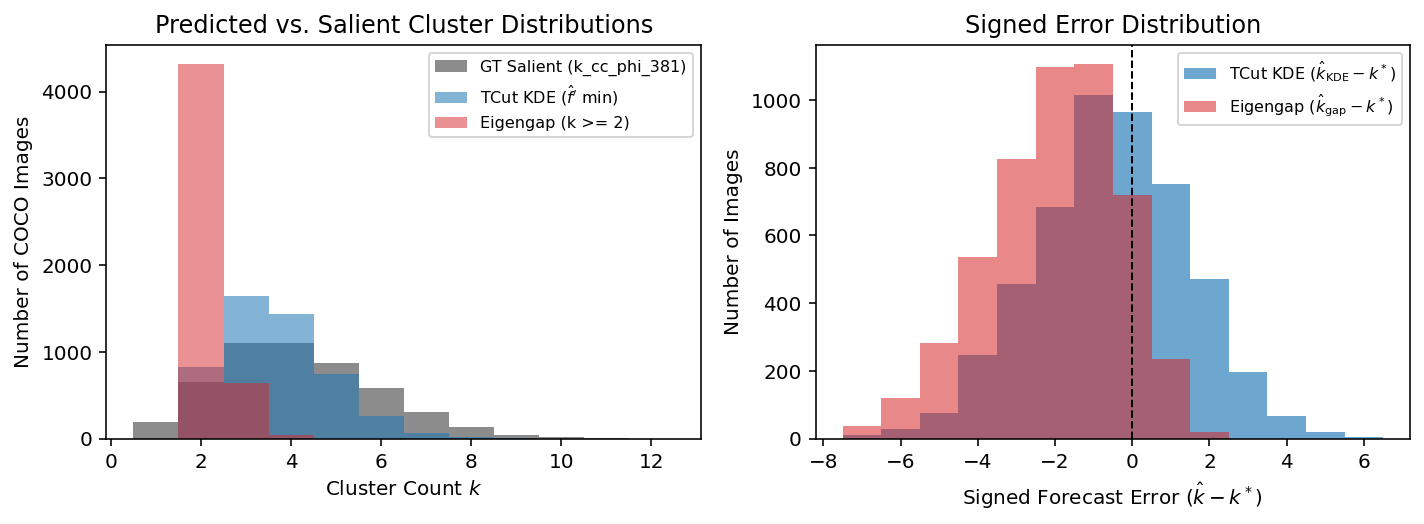}
    \caption{Estimated versus salient cluster counts on $5{,}000$ COCO-Stuff validation images. \textbf{Left:} histograms of the salient cluster count $k^*$ (ground truth, $\phi=3.81\%$), the degree-based estimate $\hat{k}_{\mathrm{KDE}}$ (TCut KDE), and the eigengap estimate $\hat{k}_{\mathrm{gap}}$ ($k\ge2$). The eigengap collapses to $k=2$ for most images. \textbf{Right:} signed forecast error $\hat{k}-k^*$. The degree-based errors are centered near zero, whereas the eigengap errors are skewed toward under-estimation.}
    \label{fig:cluster_dist}
\end{figure*}

TCut KDE has the lowest error on every error metric. It places $54.6\%$ of the images within one cluster of $k^*$, compared with $49.8\%$ for the best eigengap variant, and it has the highest exact-match rate ($19.3\%$), although only marginally above the binarized eigengap ($19.2\%$). Counting minima of $\hat f'$ is likewise better than counting peaks of $\hat f$ (MAE $2.08$), which supports the detection of shoulder modes. The advantage of TCut KDE seems to lie in smaller and less biased errors rather than in tracking image-to-image variation. For instance, during these tests, the fraction of multi-object images $k^* > 2$ where the eigengap collapsed to $\hat k=2$ was about $85.5\%$. Furthermore, the cluster count and error distributions (Figure~\ref{fig:cluster_dist}) indicate that the eigengap under-estimates by about two clusters on average, whereas the TCut KDE estimate is much closer to the distribution of $k^*$ and their errors are centered near zero.

\begin{table}[h]
\centering
\renewcommand{\arraystretch}{0.95}
\caption{Estimating the number of salient clusters $k^*$ ($\phi=3.81\%$) on $5{,}000$ COCO-Stuff validation images. Collects the mean, median, and root-mean-square absolute errors of $\hat k$ in clusters; the percentage of images with an exact $\hat k=k^*$ and $|\hat k-k^*| \le 1$ ; ``Weighted'' and ``binarized'' denote the eigengap computed on $A$ and $\hat A$, and $k\ge1,2$ indicate the smallest count allowed. Best in \textbf{bold}.}
\label{tab:eigengap_vs_kde}
\resizebox{\columnwidth}{!}{%
\begin{tabular}{lccccc}
\toprule
\textbf{Estimator} & \textbf{MAE}$\downarrow$ & \textbf{MedAE}$\downarrow$ & \textbf{RMSE}$\downarrow$ & \textbf{Exact (\%)}$\uparrow$ & \textbf{Within-1 (\%)}$\uparrow$ \\
\midrule
Eigengap ($k\ge1$, weighted)  & 3.18 & 3.0 & 3.63 & 3.7  & 16.7 \\
Eigengap ($k\ge2$, weighted)  & 2.15 & 2.0 & 2.69 & 14.4 & 41.2 \\
Eigengap ($k\ge2$, binarized) & 1.87 & 2.0 & 2.44 & 19.2 & 49.8 \\
Relative eigengap ($k\ge2$)   & 2.15 & 2.0 & 2.70 & 14.4 & 41.2 \\
KDE mode peaks ($\hat f'=0$)  & 2.08 & 2.0 & 2.64 & 15.1 & 44.4 \\
\midrule
\textbf{TCut KDE ($\hat f'$ min)} & \textbf{1.62} & \textbf{1.0} & \textbf{2.09} & \textbf{19.3} & \textbf{54.6}\\
\bottomrule
\end{tabular}%
}
\end{table}

\begin{figure}[t]
    \centering
    \includegraphics[width=\columnwidth]{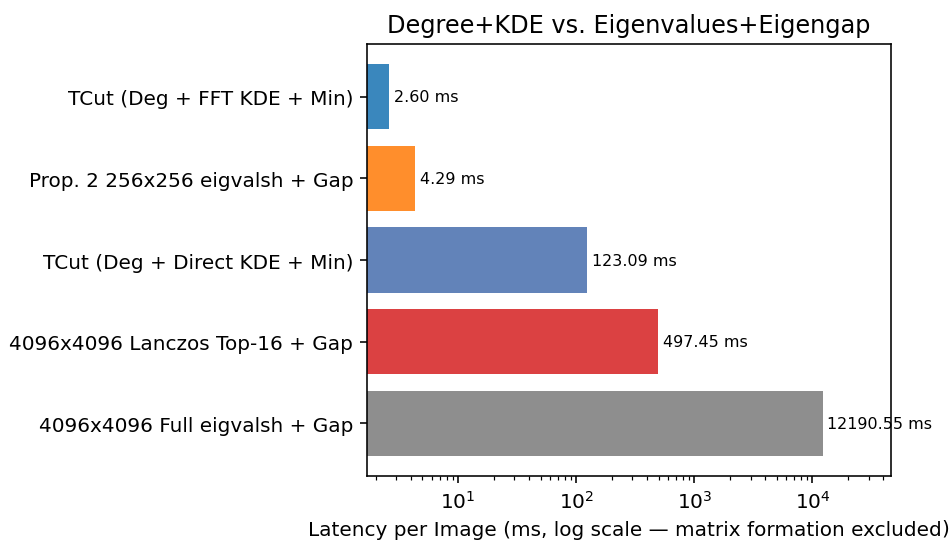}
    \caption{Per-image latency of cluster-count estimation (log scale). The degree-based estimator with an FFT KDE is about $1.65\times$ faster than the eigengap computed from the $256\times256$ matrix of Proposition~\ref{prop:thin_svd}, whereas a direct KDE and eigengaps from the dense matrix $A$ are significantly slower.}
    \label{fig:timing}
\end{figure}

\paragraph{3. Runtime of KDE estimates versus the eigengap.}
Accuracy is only part of the comparison, since the eigengap also requires the Laplacian spectrum. Figure~\ref{fig:timing} reports the per-image latency of each estimator, excluding the formation of the graph matrices. Evaluating the KDE directly takes $123$\,ms, which is slower than the eigengap computed with Proposition~\ref{prop:thin_svd} from the $256\times256$ matrix ($4.29$\,ms) and would therefore remove the speed advantage of the degree-based estimate. With the FFT-based KDE (Section~\ref{sec:deg-cluster-est}), the degree-based estimator takes $2.60$\,ms, about $1.65\times$ faster than the eigengap of Proposition~\ref{prop:thin_svd} and far faster than eigengaps computed from the dense $4096\times4096$ matrix ($497$\,ms with Lanczos for the top $16$ eigenvalues, and $12.2$\,s for a full decomposition). Overall, on $5{,}000$ COCO images, degree modes estimate the salient clusters more accurately than every eigengap variant we tested on all error metrics, and with the FFT KDE they do so at a lower cost than the cheapest eigengap.

\subsection{TCut Diagnostics and Comparisons.}
\label{sec:comparisons}

\paragraph{Why does TCut trail?} To locate the bottleneck, we omit the largest predicted cluster, used as a proxy for the background, prior to Hungarian matching (Table~\ref{tab:diagnostics}, bottom). This is an internal diagnostic that is not comparable to the baselines, which were not evaluated in this manner. On the full dataset, it raises mIoU by $10.4$ points for Bhattacharyya ($35.8\%\to46.2\%$) and by $11.8$ points for KL ($35.3\%\to47.1\%$). Foreground regions in the BT graph are therefore well localized, and the main bottleneck is one-shot $k$-means on a visually diffuse background.

\paragraph{Cost and memory.}

Table~\ref{tab:complexity} compares the full pairwise graph, the dense BT graph, and our thin SVD formulation. Comparing anchors with patches requires $32\times$ fewer distance evaluations than comparing all pairs of patches ($mn=1.05$M vs.\ $2n^2=33.6$M). Operating on $\tilde B\in\mathbb{R}^{256\times4096}$ instead of the dense $A$ reduces graph memory by $16\times$ ($4.2$ vs.\ $67.1$\,MB) and the leading-order spectral cost by approximately $240\times$ ($2.85\times10^8$ vs.\ $6.87\times10^{10}$). These figures are operation counts rather than wall-clock timings and ignore constant factors, so the realized speedup depends on the eigensolver used.

\begin{table}[t]
\centering
\renewcommand{\arraystretch}{0.92}
\caption{Per-image cost at SD latent resolution ($n{=}4096$, $m{=}256$, FP32). The thin SVD version (Proposition~\ref{prop:thin_svd}) gives equivalent partitions to the dense BT graph with $16\times$ less memory and about $240\times$ fewer leading-order spectral operations.}
\label{tab:complexity}
\resizebox{\columnwidth}{!}{%
\begin{tabular}{lcccc}
\toprule
\textbf{Pipeline} & \textbf{Dist.\ evals} & \textbf{Graph RAM} & \textbf{Degrees} & \textbf{Spectral ops} \\
\midrule
Full pairwise ($n \times n$, SKL) & $2n^2$ ($33.6\text{M}$) & $67.1\text{ MB}$ & $O(n^2)$ & $O(n^3)$ ($\sim\!6.9{\times}10^{10}$) \\
Dense BT ($A{=}B^{\top}B$) & $mn$ ($1.05\text{M}$) & $67.1\text{ MB}$ & $O(mn^2)$ & $O(n^3)$ ($\sim\!6.9{\times}10^{10}$) \\
\textbf{Thin SVD BT} & $\mathbf{mn}$ ($\mathbf{1.05\text{M}}$) & $\mathbf{4.2\text{ MB}}$ & $\mathbf{O(mn)}$ & $\mathbf{O(m^2 n)}$ ($\mathbf{\sim\!2.9{\times}10^{8}}$) \\
\bottomrule
\end{tabular}%
}
\end{table}

\paragraph{Bhattacharyya Distance and Threshold Calibration.}
We empirically observe that replacing symmetrized KL with the Bhattacharyya distance within the DiffSeg pipeline decreased segmentation stage runtime due to simpler computation (detailed in Appendix~\ref{sec:kl_bhat_appendix}), while maintaining the same mask accuracy. However, to select the binarizing threshold $\tau_B$ (Section~\ref{sec:deg-cluster-est}) without labels, we regress $\DB$ on symmetrized KL over DiffSeg's three merging stages. For the first stage, the fit is
\begin{equation}
    \tau_{B,1} = 0.098\,e^{\tau_{K,1}} + 0.26,
\label{eq:tau_calibration}
\end{equation}
and the linear fits for stages 2 and 3 are $\tau_{B,2}=0.2667\,\tau_{K,2}$ and $\tau_{B,3}=0.2889\,\tau_{K,3}$. At DiffSeg's KL threshold $\tau_{K,1}=0.90$ this gives $\tau_B=0.50$, the value used in Eq.~\eqref{eq:bhat_thresh}. Exact visualizations of the three stage regressions and runtime effects in the DiffSeg pipeline with the substitution of Bhattacharyya distance are given in Appendix~\ref{sec:kl_bhat_appendix}.

\subsection{Adding Semantics}
\label{sec:semantic-section}
DiffSeg introduced a separate method to add labels to generated segmentation masks from a generated caption (\eg, through the BLIP captioning model)~\cite{diffseg}. The general problem is that this labeling is effectively a separate process, independent of mask generation.

We propose a more integrated extension to the TCut method (which still utilizes a generated caption) in Appendix~\ref{sec:semantic-appendix}, inspired by Markov chain distributions on a bipartite graph.
\section{Conclusion}
\label{sec:conclusion}

The use of pre-trained Stable Diffusion models as a substrate for unsupervised zero-shot image segmentation has grown rapidly since DiffSeg~\cite{diffseg} first introduced this connection. In tandem with this line of work, the application of graph-theoretic methods to the attention representations of these models has steadily advanced. Each step has refined both how the graph is constructed from attention tensors and how it is partitioned into semantically coherent regions. TCut contributes to this progression with two new techniques grounded in algebraic graph theory.

We introduce a simple and inexpensive framework for building self-attention graphs and forecasting the number of object clusters before segmentation masks are computed. The bipartite projection allows a thin SVD that yields faster, lower-memory computation of degree vectors and Laplacian eigenvalues, structured by the Hellinger metric geometry between the pixel and anchor grids. Empirically, counting the modes of the BT degree distribution with a kernel density estimate recovers the number of salient object clusters (which maximize mask quality under spectral clustering) with both lower error and greater speed than the classic eigengap heuristic. These gains in cluster estimation and computational structure do not translate well to overall mask quality: TCut outperforms DiffCut but remains behind DiffSeg and MAN-C (using a Normalized Cut), due to similar size regions and fragmented backgrounds skewing the degree distribution.  

Thus, a number of different research directions emerge from this work. The BT attention graph is a weighted symmetric adjacency matrix and is therefore immediately compatible with graph partitioning algorithms beyond the standard spectral clustering we have applied here. In particular, the Normalized Cut formulations could be especially potent given the optimizations of calculating eigenvalues quickly through a thin SVD representation. Second, since TCut localizes foreground regions well, combining it with a foreground--background method such as GrabCut~\cite{grabcut} is promising. Third, combining degree modes with common spectral methods like eigenvalue multiplicity~\cite{zelnik2004} could also resolve equal-scale regions. Finally, evaluation on additional datasets, with oracle-$k$ upper bounds, would clarify the potential of degree-based forecasting.

TCut represents a first step forward, forming a promising mathematical framework for interpreting self-attention maps into a new graph structured by the topology of similarity metrics, that opens multiple avenues for future research and significantly improved mask quality.

\section*{LLM Usage Statement}
We used large language models (Google Gemini, Anthropic Claude) to run additional tests, codify mathematical formulations, and significantly rewrite and simplify the text of this manuscript, format it in the CVPR~2027 \LaTeX\ template. The ideas, method, experiment design, and results are the authors' own, and the authors reviewed and take responsibility for all content.

{
    \small
    \bibliographystyle{ieeenat_fullname}
    \bibliography{references}
}

\clearpage
\appendix
\section{Proofs}
\label{sec:proofs}
This appendix proves the three propositions of Section~\ref{sec:methods}: the Hellinger co-attention bound (Proposition~\ref{prop:hellinger}), the exact thin SVD equivalence (Proposition~\ref{prop:thin_svd}), and the planted-block degree scaling (Proposition~\ref{prop:block_degree}).

\subsection{Proof of Proposition~\ref{prop:hellinger}}
\label{sec:proof_hellinger}
\begin{proof}
For discrete distributions, $D_H^2(P,Q)=\tfrac12\sum_x(\sqrt{P(x)}-\sqrt{Q(x)})^2=1-\BC(P,Q)$. Since $D_H=\tfrac1{\sqrt2}\|\sqrt P-\sqrt Q\|_2$ is proportional to a Euclidean distance, it satisfies the triangle inequality:
\begin{equation*}
\begin{aligned}
    D_H(P_i,P_j) &\le D_H(P_i,P_k)+D_H(P_k,P_j) \\
    &=\sqrt{1-B_{ki}}+\sqrt{1-B_{kj}}=s
\end{aligned}
\end{equation*}

If $s\le1$, squaring gives $1-\BC(P_i,P_j)\le s^2$, which is the bound in Eq.~\eqref{eq:hellinger_bound}. Substituting $B=e^{-D}$ and taking $-\ln$ of both sides of that bound yields Eq.~\eqref{eq:hellinger_bound_D}: since $-\ln$ is decreasing, $\DB(P_i,P_j)=-\ln\BC(P_i,P_j)\le-\ln(1-s^2)$, which is finite when $s<1$. For small $D_{ki},D_{kj}$ we have $1-e^{-D}\approx D$ and $-\ln(1-s^2)\approx s^2$, giving the approximation $s^2\approx(\sqrt{D_{ki}}+\sqrt{D_{kj}})^2$ stated after Proposition~\ref{prop:hellinger}.
\end{proof}

\subsection{Proof of Proposition~\ref{prop:thin_svd}}
\label{sec:proof_thin_svd}
\begin{proof}
(1) By associativity, $\mathbf d=(B^{\top}B)\one_n=B^{\top}(B\one_n)$. Computing $\mathbf s=B\one_n\in\mathbb{R}^m$ takes $m(n-1)$ additions, and computing $B^{\top}\mathbf s$ takes about $mn$ multiply-adds, so the total is $O(mn)$ (about $2mn$ operations to leading order; exactly $2mn-m-n$ additions when $B$ is binary). Since $B\ge0$ has no zero column, every $d_i>0$.

(2) Substituting $A=B^{\top}B$ gives $L_{\mathrm{sym}}=I_n-D_P^{-1/2}B^{\top}BD_P^{-1/2}=I_n-\tilde B^{\top}\tilde B$. With the thin SVD $\tilde B=U\Sigma V^{\top}$ ($V^{\top}V=I_m$) we get $\tilde B^{\top}\tilde B=V\Sigma^2V^{\top}$, hence $L_{\mathrm{sym}}\mathbf v_r=(1-\sigma_r^2)\mathbf v_r$. Any $\mathbf w\perp\mathrm{col}(V)$ satisfies $\tilde B\mathbf w=\mathbf 0$ and so $L_{\mathrm{sym}}\mathbf w=\mathbf w$: these are the remaining $n-m$ eigenvalues, all equal to $1$. Finally, $\lambda_r\in[0,1]$: the matrix $D_P^{-1/2}AD_P^{-1/2}$ is similar to the row-stochastic matrix $D_P^{-1}A$, so its eigenvalues are at most $1$ in absolute value, and since it equals $\tilde B^{\top}\tilde B\succeq0$, they lie in $[0,1]$. The vector $D_P^{1/2}\one_n$ is an eigenvector with eigenvalue $1$, so $\sigma_1=1$ and $\lambda_1=0$.
\end{proof}

\subsection{Proof of Proposition~\ref{prop:block_degree}}
\label{sec:proof_block_degree}
\begin{proof}
Fix $i\in C_c$. By Eq.~\eqref{eq:fast_degree}, $\hat d_i=\sum_{k}\hat B_{ki}\sum_j\hat B_{kj}$. Split the anchors into those in $C_c$ (count $m_c=rn_c$) and those in $C_{c'}$, $c'\ne c$ (count $m_{c'}=rn_{c'}$).
\begin{itemize}
    \item For $k\in C_c$: $\Pr[\hat B_{ki}=1]=p_c$. Given $\hat B_{ki}=1$ (the term $j=i$ contributes $\hat B_{ki}^2=\hat B_{ki}$, and the other entries are independent), $\mathbb{E}[s_k\mid\hat B_{ki}=1]=p_cn_c+q(n-n_c)+(1-p_c)$.
    \item For $k\in C_{c'}$: $\Pr[\hat B_{ki}=1]=q$, and $\mathbb{E}[s_k\mid\hat B_{ki}=1]=p_{c'}n_{c'}+q(n-n_{c'})+(1-q)$.
\end{itemize}
Multiplying by $m_cp_c$ and $m_{c'}q$ and summing over all blocks gives
\begin{equation*}
\begin{aligned}
    \mathbb{E}[\hat d_i] &= r\,p_c^2\,n_c^2 + r\,q\,p_c\,n_c(n-n_c)\\
    &\quad + r\,q\sum_{c'\ne c}n_{c'}\big[p_{c'}n_{c'}+q(n-n_{c'})\big]+O(rn),
\end{aligned}
\end{equation*}
where the $O(rn)$ term collects the self-edge terms $rn_cp_c(1-p_c)+r(n-n_c)q(1-q)$. We approximate with the leading term (for $q=0$ the exact value is $rp_c^2n_c^2+rp_c(1-p_c)n_c\approx rp_c^2n_c^2$), which is Eq.~\eqref{eq:block_degree}.
\end{proof}

\section{Semantic TCut: Labeling the Masks}
\label{sec:semantic-appendix}

\subsection{Previous Work on Semantic Labeling of Segmentation Masks}

Unsupervised zero-shot segmentation methods that construct graphs from diffusion model attention layers have, by and large, focused exclusively on the quality of the segmentation \emph{masks} themselves, leaving the question of semantic labeling, assigning human-interpretable category names to each predicted region, largely unaddressed. The most directly relevant prior work is Semantic DiffSeg~\cite{diffseg}, proposed as an extension of DiffSeg. Semantic DiffSeg introduces three additional components on top of the DiffSeg pipeline to produce labeled masks: \emph{Vocabulary Generation}, \emph{Cross-Attention Extraction}, and \emph{Aggregation \& Prediction}. In Vocabulary Generation, an off-the-shelf image captioning model (BLIP) generates a natural language caption for the input image, from which all nouns are extracted using the NLTK toolkit to form the candidate label vocabulary. In Cross-Attention Extraction, the generated caption is re-introduced as a text conditioning input to the Stable Diffusion model, and the cross-attention maps corresponding specifically to the noun tokens are extracted across all 16 cross-attention layers and aggregated into a per-noun spatial attention map at full resolution. These two steps, Vocabulary Generation and Cross-Attention Extraction, are adopted directly in our Semantic TCut extension.

\subsection{Bipartite Interpretation of the Cross-Attention Layer}
\label{sec:crossattn_graph}

Once the cross-attention maps are aggregated as in the Vocabulary Generation and Cross-Attention Extraction steps above, they admit a natural interpretation as a weighted bipartite graph. Specifically, following the same sampling-grid construction used to build the BT attention graph (Section~\ref{sec:bt-attention-graph-construction}), one can isolate the $16 \times 16$ anchor grid of pixel positions and construct a biadjacency matrix whose rows index the sampled pixels and whose columns index the extracted nouns. Each entry $B_{\mathcal{C},ij}$ records the aggregated cross-attention weight between pixel $i$ (from the anchor grid) and noun $j$ (from the caption vocabulary), representing the approximate affinity between that spatial location and the semantic concept named by the noun. These weights are derived directly from the cross-attention tensors using the NLTK-extracted noun indices, and are softmax-normalized across purely the nouns, producing a probability distribution.

\begin{figure}[ht]
    \centering
    \resizebox{0.62\columnwidth}{!}{%
\begin{tikzpicture}[
    pixel/.style = {circle, draw, fill=gray!20, minimum size=7mm, inner sep=0, line width=0.4pt},
    noun/.style  = {ellipse, draw, fill=gray!10, minimum width=16mm, minimum height=7mm, inner sep=2pt, font=\small, line width=0.4pt},
    edgeH/.style = {-, line width=1.0pt, blue!65!black, opacity=0.85},
    edgeM/.style = {-, line width=0.55pt, blue!55!black, opacity=0.70},
    edgeL/.style = {-, line width=0.25pt, blue!40!black, opacity=0.55},
    lbl/.style   = {font=\small},
    brk/.style   = {font=\normalsize, gray},
]

\node[pixel] (P1) at (0, 3.6) {};
\node[pixel] (P2) at (0, 2.4) {};
\node[pixel] (P3) at (0, 1.2) {};
\node[brk]           at (0, 0.5) {$\vdots$};
\node[pixel] (P4) at (0,-0.2) {};
\node[pixel] (P5) at (0,-1.4) {};
\node[pixel] (P6) at (0,-2.6) {};

\draw[decorate, decoration={brace, amplitude=0pt, raise=-3pt}, line width=0.4pt]
    (-0.5, 3.95) -- (-0.5, -2.95)
    node[midway, left=8pt, font=\small, align=center] {$16 \times 16$\\anchor grid};

\node[noun] (N1) at (4.5, 2.6) {noun $1$};
\node[noun] (N2) at (4.5, 1.1) {noun $2$};
\node[brk]        at (4.5, 0.1) {$\vdots$};
\node[noun] (Nn) at (4.5,-1.0) {noun $w$};

\draw[edgeH] (P1) -- (N1);
\draw[edgeH] (P2) -- (N1);
\draw[edgeH] (P3) -- (N2);
\draw[edgeH] (P5) -- (Nn);

\draw[edgeM] (P1) -- (N2);
\draw[edgeM] (P3) -- (N1);
\draw[edgeM] (P4) -- (N2);
\draw[edgeM] (P6) -- (Nn);

\draw[edgeL] (P2) -- (Nn);
\draw[edgeL] (P4) -- (N1);
\draw[edgeL] (P5) -- (N2);
\draw[edgeL] (P6) -- (N2);

\end{tikzpicture}%
}
    \caption{Cross-attention maps aggregated from the 16 cross-attention layers of the Stable Diffusion U-Net can be reformatted as a weighted bipartite graph. Pixels from the $16 \times 16$ sampling grid form one partition; noun tokens extracted from an image caption via NLTK form the other. Edge thickness visualizes the strength of cross-attention affinity between each pixel and noun.}
    \label{fig:crossattn_graph}
\end{figure}
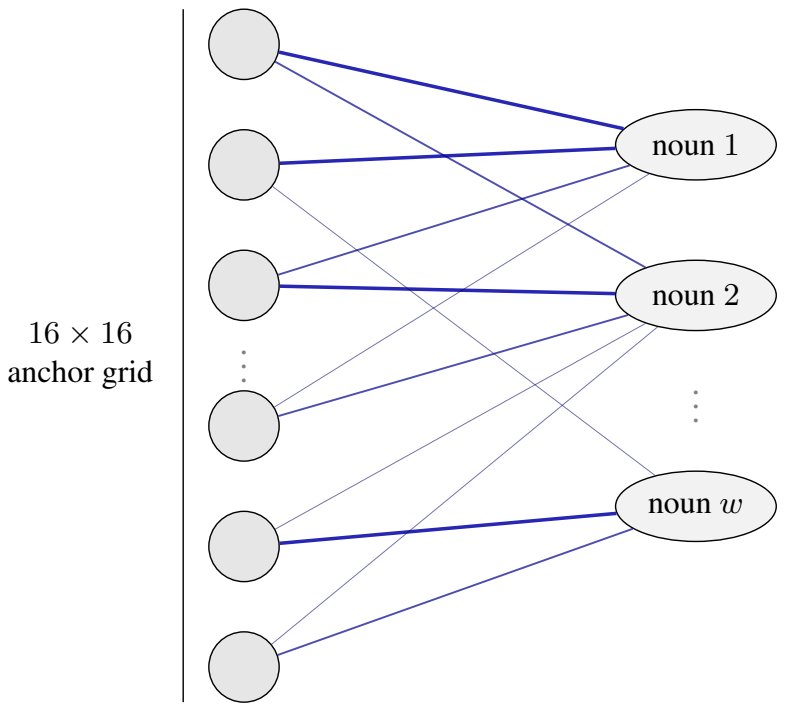

The resulting bipartite structure is illustrated in Fig.~\ref{fig:crossattn_graph}: one partition consists of the sampled pixel positions arranged in the $16 \times 16$ grid, and the other consists of the $w$ noun nodes extracted from the image caption. Edge weights encode cross-attention affinity between each pixel--noun pair.

\subsection{Algorithm}
\label{sec:semantic_alg}

With the cross-attention bipartite graph in hand, we propose the following extension to TCut to assign semantic noun labels to each predicted segmentation mask. The full algorithm proceeds as follows:

\begin{enumerate}
    \item Generate the weighted biadjacency transpose matrix $B^TB$ from the self-attention layers and construct the BT attention graph.
    \item Estimate the number of object groups $\hat{k}$ from the degree distribution of the BT attention graph, and apply spectral clustering to generate $\hat{k}$ object masks.
    \item Construct the cross-attention bipartite graph's biadjacency matrix $B_{\mathcal{C}}$ using the Vocabulary Generation and Cross-Attention Extraction steps of Semantic DiffSeg~\cite{diffseg}.
    \item For each spectral clustering group $g \in \{1, \ldots, \hat{k}\}$, construct a binary indicator vector $\mathbf{v}_g \in \{0,1\}^{|\mathcal{V}_S|}$ with a $1$ at each pixel position in the sampling grid belonging to group $g$.
    \item ``Disperse'' $\mathbf{v}_g$ through the cross-attention bipartite graph via matrix multiplication: $\mathbf{s}_g = B_{\mathcal{C}}^T \mathbf{v}_g \in \mathbb{R}^{w}$, where $w$ is the number of nouns. This operation is equivalent to one step of a Markov chain or a single forward pass through a one-layer neural network, and yields a score vector over the noun vocabulary reflecting which noun concepts the pixels in group $g$ are most associated with under cross-attention.
    \item Assign the noun label $\hat{n}_g$ to each generated mask $g$ utilizing the ranking method in Algorithm~\ref{alg:assignment}.
\end{enumerate}
\begin{figure}[h]
    \centering
    \includegraphics[width=\columnwidth]{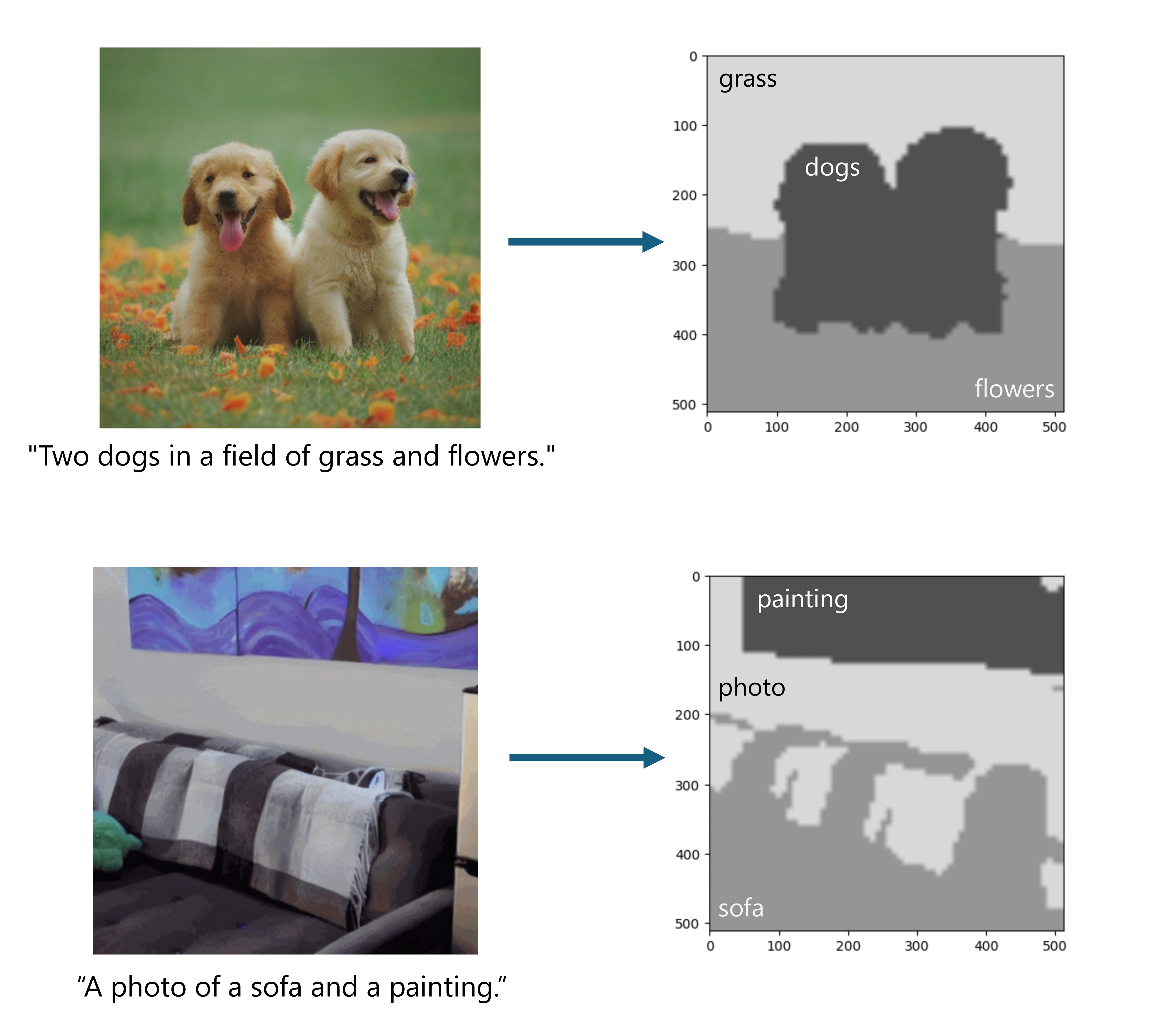}
    \caption{Qualitative examples of the semantic TCut extension with preexisting captions. The second image, being noisier, illustrates this extension's limitations in identifying a caption noun to label a given mask.}
    \label{fig:semantic_algorithm}
\end{figure}

\begin{algorithm}
\caption{Noun-Mask Assignment}\label{alg:assignment}
\begin{algorithmic}
\Require $\textbf{S}=\{\mathbf{s}_{g_1}, \dots, \mathbf{s}_{g_{\hat{k}}}\}$, 

\State $\mathcal{L} = \textbf{sort}(g \in \{1, \dots, \hat{k}\} \textbf{ by } \textbf{S}[g])$
\State Initialize $\textbf{M} = []$ \Comment{All labeled masks}
\State Initialize $\textbf{N} = []$ \Comment{All labeled nouns}
\While{$|\textbf{M}|\ne \hat{k}$} 

\For{$g$ in $\mathcal{L}$}
    \If{$g \not \in \textbf{M}$}
        \State $w = \arg\max[\textbf{S}[g]]$
        \If{$w \not\in \textbf{N}$}
            \State Add $g$ to $\textbf{M}$
            \State Add $w$ to $\textbf{N}$
            \State $\hat{n}_{g} = w$ \Comment{Assign noun label}
        \EndIf
        \State $\textbf{S}[g][w] = -1$ \Comment{Discard noun for mask}
    \EndIf
\EndFor
\EndWhile

\end{algorithmic}
\end{algorithm}
\section{KL Divergence and Bhattacharyya Distance Comparisons}
\label{sec:kl_bhat_appendix}
\begin{figure}[ht]
    \centering
    \includegraphics[width=0.8\columnwidth]{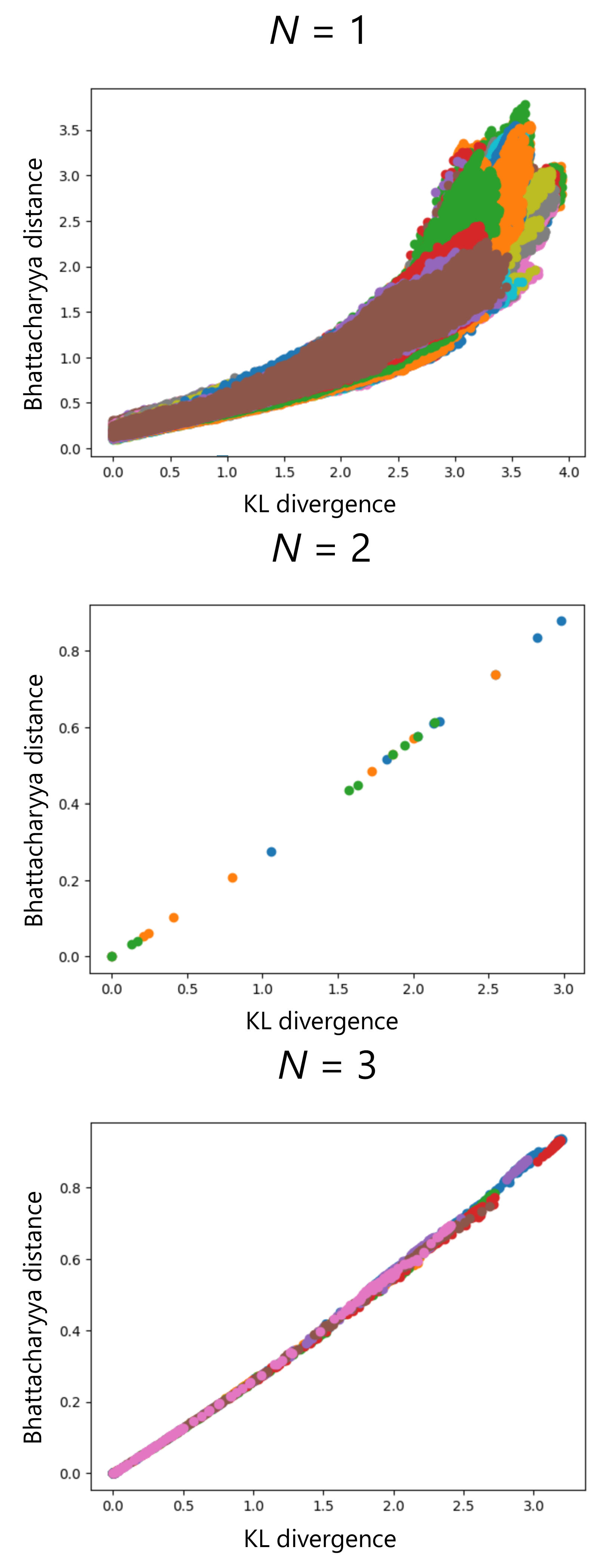}
    \caption{Symmetrized KL divergence versus Bhattacharyya distance $D_B$ across DiffSeg's three merging stages (denoted by $N$) on one COCO-Stuff-27 image, color-coded by anchor-grid slice. Regressing on these plots maps DiffSeg's KL threshold $0.90$ to $\tau_B=0.50$.}
    \label{fig:kl_bhat_curves}
\end{figure}

We report two results related to the conversion and comparison between KL divergence (used in DiffSeg) and the Bhattacharyya distance used to build affinity matrices for TCut. Figure~\ref{fig:kl_bhat_curves} reports a scatter plot of KL divergence and Bhattacharyya distance values for various attention map comparisons in a single pass-through of an image. This leads to the regressions utilized in converting thresholds $\tau_K$ to $\tau_B$ (Eq.~\eqref{eq:tau_calibration}). Table~\ref{tab:kl_bhat_times} reports the mean stage-wise runtime of the DiffSeg pipeline when its symmetrized KL divergence is replaced by the Bhattacharyya distance.

\begin{table}[h]
\centering
\caption{Mean stage-wise runtime (s) over 20 COCO-Stuff-27 images, symmetrized KL versus Bhattacharyya distance in the DiffSeg pipeline.}
\label{tab:kl_bhat_times}
\resizebox{\columnwidth}{!}{%
\begin{tabular}{lccc}
\toprule
\textbf{Pipeline stage} & \textbf{Sym.\ KL (s)} & \textbf{Bhattacharyya (s)} & \textbf{Change} \\
\midrule
SD encoder forward & $2.42$ & $2.26$ & $-6.6\%$ \\
Attention aggregation \& divergence & $49.17$ & $39.63$ & $-19.4\%$ \\
Graph merging / segmentation & $5.04$ & $4.03$ & $-20.0\%$ \\
\midrule
\textbf{Total} & $\mathbf{56.63}$ & $\mathbf{45.92}$ & $\mathbf{-18.9\%}$ \\
\bottomrule
\end{tabular}%
}
\end{table}

\clearpage
\twocolumn[{%
    \section{Additional Visualization}\label{sec:additional_visualization}
    \centering
    \captionsetup{hypcap=false}
    \includegraphics[width=\textwidth]{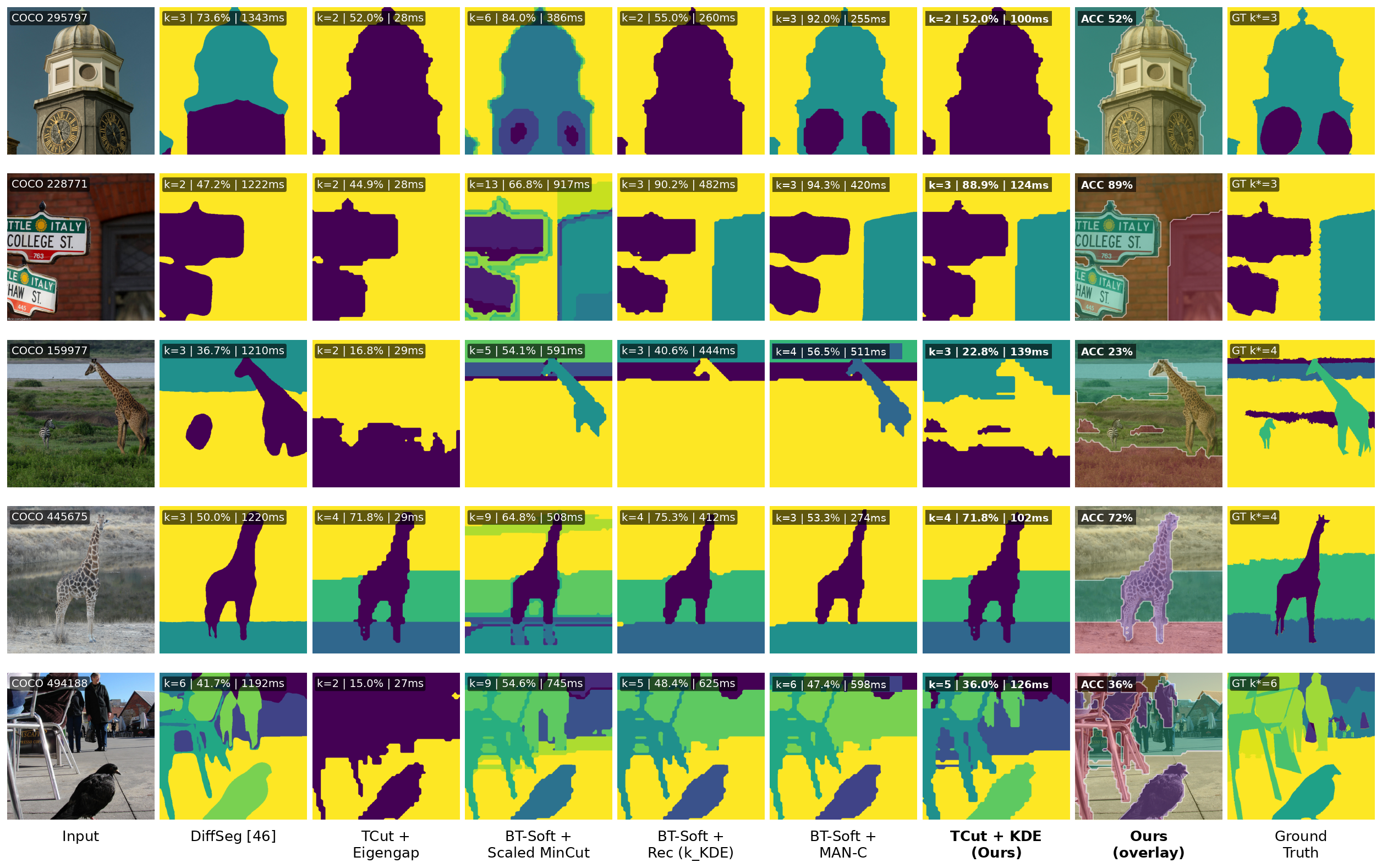}
    \captionof{figure}{Qualitative comparison of various unsupervised zero-shot segmentation methods on COCO-Stuff images. This includes SOTA methods like DiffSeg, Scaled MinCut and MAN-C on the BT attention graph, and finally with TCut using both the classical eigengap and the KDE estimate we introduce.}
    \label{fig:mask_comparisons}

    \includegraphics[width=\textwidth]{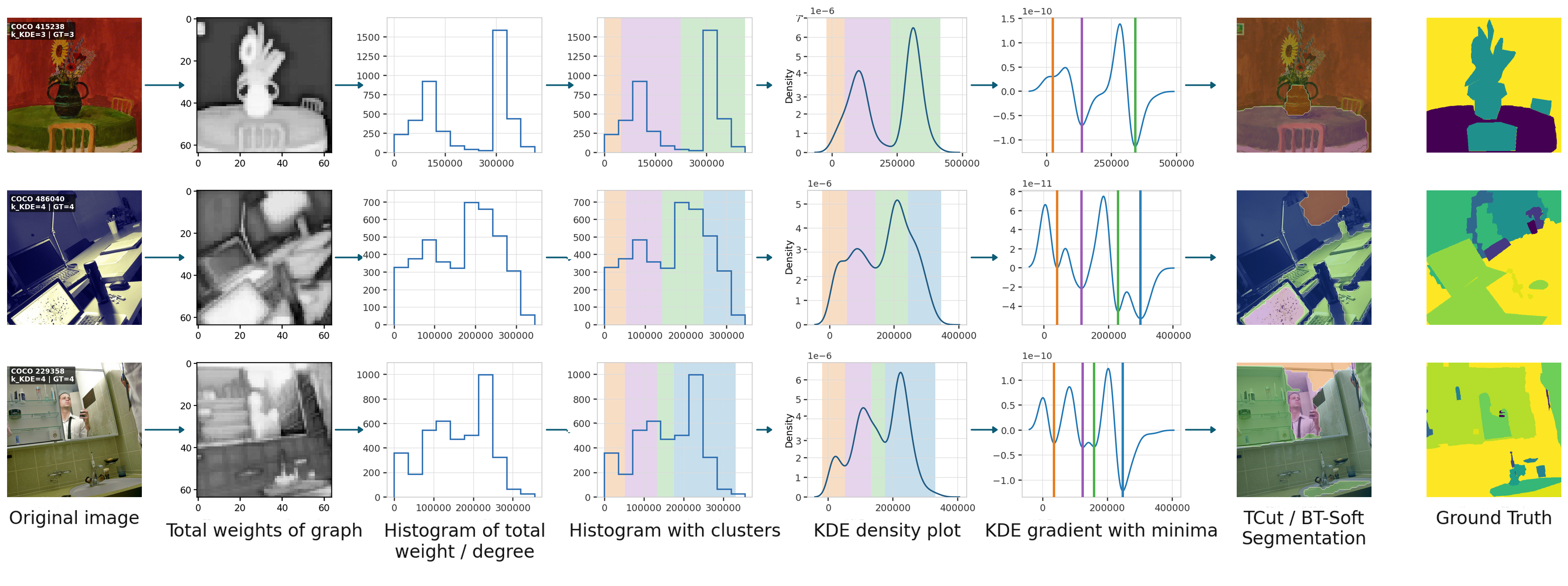}
    \captionof{figure}{Examples of each stage of the KDE degree distribution cluster counting methodology on COCO images. The specific clusters of the degree distribution and KDE are highlighted according to their associated gradient $\hat{f}'$ minima.}
    \label{fig:kde_estimate_examples}
}]

\end{document}